\documentclass[conference]{IEEEtran}
\usepackage[T1]{fontenc}
\usepackage[utf8]{inputenc}
\usepackage{graphicx}
\usepackage{amsmath,amssymb}
\usepackage{booktabs,tabularx}
\usepackage{xcolor}
\usepackage{microtype}
\usepackage{url}
\usepackage{cite}
\title{Quantifying Prompt-Induced Structural Uncertainty in LLM Reasoning with Markov Models: A Case Study in Clinical Depression Detection}
\author{\IEEEauthorblockN{Giuliano Lorenzoni, Paulo Alencar, Donald Cowan}
\IEEEauthorblockA{David R. Cheriton School of Computer Science, University of Waterloo, Waterloo, Canada\\
\{glorenzo,palencar,dcowan\}@uwaterloo.ca}}
\begin{document}
\maketitle
\begin{abstract}
Large Language Models (LLMs) can generate different reasoning traces under
repeated stochastic inference, while prompting strategies can further reshape
the structure of those traces. Yet prompting evaluations typically focus on
output-level metrics such as accuracy or F1, providing limited information
about prompt-induced uncertainty in generated reasoning structure. We propose
an empirical Markovian abstraction for characterizing structural variation
in observable, model-generated rationale traces through transitions between
discrete semantic categories. This descriptive representation does not assume
that the underlying autoregressive generation mechanism is Markovian over
those categories. The framework characterizes prompt-conditioned transition
diversity, trajectory length, recurrence, finite-sample structural variability,
and inter-strategy divergence without interpreting these quantities as model
confidence or latent epistemic uncertainty. On the DAIC-WOZ clinical interview
dataset, we compare Direct Instruction (DI), Structured Reasoning (SR), and
Chain-of-Thought (CoT) under in-sample and out-of-sample evaluation. The
strategies exhibit distinct observed structural profiles: DI produces more concentrated transition
dynamics and shorter trajectories, CoT exhibits greater transition diversity
and longer trajectories, and SR occupies an intermediate regime. These patterns
remain qualitatively consistent across evaluation regimes and controlled
ablations. The results illustrate how complementary trace descriptors reveal
prompt-conditioned structural variation not summarized by output-level
performance alone; they do not establish reasoning faithfulness or a ranking
of decision reliability. 
In sensitive domains such as depression-related clinical
interview analysis, such structural observability offers
a complementary basis for auditing prompt-dependent
behavior without implying clinical validity or
decision reliability.

\end{abstract}

\section{Introduction}

Large Language Models (LLMs) are increasingly deployed in decision-support
settings where understanding the variability of generated behavior is
important. Under stochastic decoding, repeated executions may produce
different reasoning traces, while the prompting strategy determines how that
reasoning is elicited and structured. Evaluating prompting strategies only
through final accuracy or F1 therefore leaves an important question unresolved:
how does the choice of prompt reshape uncertainty in the structure of generated
reasoning trajectories?

Two prompting strategies can achieve similar predictive performance while
inducing substantially different transition patterns, trajectory lengths,
recurrence behavior, or reproducibility across stochastic samples. We refer
to these observable differences as \emph{structural reasoning uncertainty}.
The term is used narrowly: it characterizes diversity and variability in
generated trajectory structure and does not denote model confidence,
epistemic uncertainty, or access to the model's latent causal reasoning
process.

This work is guided by three questions. First, do different prompting
strategies induce measurably different structural uncertainty profiles under
repeated stochastic reasoning generation? Second, how do these profiles
differ in transition diversity, trajectory length, recurrence, finite-sample
structural variability, and state-distribution divergence? Third, are the
resulting prompt-conditioned patterns qualitatively consistent when moving
from in-sample to out-of-sample evaluation?

To address these questions, we represent generated reasoning trajectories as
empirical Markov processes over discrete semantic states. Intermediate
reasoning-trace segments are mapped to semantic states, and transitions
between those states provide a structural abstraction of the generated
trajectories. This enables established stochastic-process measures to
characterize properties such as transition entropy, absorption behavior,
recurrence, finite-sample structural variability, and inter-strategy
divergence---properties that remain largely invisible under conventional
output-based evaluation.

Under this view, prompting strategies are treated as experimental
interventions that induce distinct regimes of reasoning-trajectory structure.
Importantly, these regimes should not be interpreted as a ranking of reasoning
quality. Lower transition entropy indicates more concentrated observed
transition dynamics, whereas higher entropy indicates greater transition
diversity; neither quantity by itself implies better reasoning or greater
model certainty.

We evaluate the framework on the DAIC-WOZ clinical interview dataset under
both in-sample and out-of-sample regimes. Classification decisions are
produced deterministically for each input--strategy pair and then used as
fixed anchors for repeated stochastic reasoning-trace generation. Because
semantic state construction is performed independently within each split,
our cross-regime analysis concerns the consistency of aggregate structural
patterns rather than the stability of a single shared semantic state space. This distinction is particularly relevant in sensitive domains such as depression-related clinical interview analysis, where evaluating how prompting shapes observable reasoning behavior can complement predictive assessment without establishing the clinical correctness or faithfulness of generated explanations.

Our contributions are threefold. First, we formulate prompting strategy as a
measurable source of structural reasoning uncertainty under repeated
stochastic generation. Second, we provide a Markovian framework for comparing
prompt-conditioned transition diversity, recurrence, trajectory length,
finite-sample structural variability, and distributional divergence. Third,
we show empirically that DI, SR, and CoT induce distinct observed structural
profiles that complement conventional output-level evaluation.

\section{Related Work}
\label{sec:related_work}

\subsection{Prompting Strategies and Reasoning Elicitation}

Transformer-based language models provide the foundation for modern prompted generation \cite{vaswani2017attention,brown2020language}. Prompt wording, demonstration selection, and instruction structure can affect output behavior and evaluation outcomes.
A large body of work has proposed prompting methods to elicit or improve reasoning, including chain-of-thought (CoT) prompting \cite{wei2022cot}, zero-shot reasoning triggers \cite{kojima2022zeroshot}, and self-consistency decoding that aggregates answers across sampled reasoning paths \cite{wang2022selfconsistency}.
Complementary studies show that prompt format and demonstration choices can make few-shot predictions unstable, motivating contextual calibration \cite{zhao2021calibrate}; rigorous few-shot evaluation must also distinguish prompt or example selection from generalization \cite{perez2021truefewshot}.
At a broader level, surveys have consolidated prompt-based learning as a unifying paradigm across NLP tasks \cite{liu2021pretrainpromptpredict}.

From an engineering perspective, reusable prompt patterns offer a systematic way to document and adapt instruction structures across tasks \cite{white2024promptpatterns}.
In parallel, robustness-focused benchmarks and toolkits have been introduced to quantify sensitivity to prompt perturbations and to standardize stress-testing protocols for prompted LLMs \cite{zhu2023promptbench}. Our paper builds on these insights by treating prompting strategies as
experimental interventions $p \in P$ and shifting the analytical target
from task-level performance to prompt-induced structural uncertainty in
stochastic reasoning trajectories generated under controlled sampling
(Section~\ref{sec:method}).

\subsection{Modeling and Comparing Reasoning Dynamics with Markov Structure}

Work on explanation faithfulness shows that model-generated rationales may not faithfully reflect factors affecting a prediction \cite{turpin2023unfaithful} and that attention weights should not automatically be treated as explanations \cite{jain2019attention}.
These findings motivate a descriptive analysis of the structure and variability of generated textual rationales, without treating an individual rationale as a faithful account of internal decision-making.

A complementary theoretical perspective represents autoregressive language generation as a Markov chain over a large token-history state space \cite{zekri2024llmsmarkov}. This construction differs from ours: the states in our empirical abstraction are semantic categories assigned to segments of observable, post-decision rationale text, not full token histories or internal model states. We use the resulting transition statistics to compare structural descriptors across prompts and dataset splits; we do not assume that semantic categories satisfy the first-order Markov property of the model's underlying computation (Section~\ref{sec:method}).

\subsection{Clinical-Interview Benchmarks for Depression Detection}

Clinical interview corpora have become a standard empirical substrate for studying depression detection under realistic conversational settings, where inputs are long, heterogeneous, and include clinically relevant cues expressed in natural language.
The Distress Analysis Interview Corpus (DAIC) documents human--computer interviews developed for the analysis of psychological distress; its DAIC-WOZ subset is commonly used for depression-related modeling \cite{gratch2014daic}.
Related evaluation campaigns such as the Audio/Visual Emotion Challenge (AVEC) further systematized depression and affect recognition tasks, helping establish reproducible protocols, metrics, and baselines across modalities \cite{valstar2016avec,ringeval2017avec}.

Within this line, prior work has explored modeling clinical interviews using sequential and representation-learning approaches that combine linguistic and acoustic cues, highlighting the challenges of extracting predictive evidence from interview sequences \cite{alhanai2018detecting}.
In contrast to work focused on predictive performance, we use clinical-interview transcripts as a semantically rich testbed for describing prompt-dependent textual rationale structure, separating fixed classification outputs from stochastic rationale generation without claiming clinical validity (Section~\ref{sec:method}).

\section{Methodology}

\noindent\textbf{Scope of the abstraction.}
We fit a first-order empirical transition summary to
sequences of semantic categories derived from generated
text. This is a descriptive approximation at the level
of observed trace segments, not a claim that the LLM
token generator, attention mechanism, or internal
computational state satisfies a first-order Markov
property. Two occurrences of the same cluster label
need not correspond to the same contextual or hidden
state. Consequently, the resulting statistics
characterize the encoded traces, not causal or
faithful internal reasoning.

\label{sec:method}

\subsection{Notation and Problem Setup}
\label{subsec:method_notation}

Let $\mathcal{D}=\{(x_i,y_i)\}_{i=1}^{N}$ denote a dataset of $N$ inputs (sentences, questions, or transcripts) with gold labels $y_i$ when available.
Let $\mathcal{P}$ be a finite set of prompting strategies. We study a single experimental regime designed to characterize prompt-induced reasoning-trace dynamics.
All analyses are conducted under a prompt-only setting. For each fixed input--strategy pair, the stochastic variability analyzed in this work arises from repeated reasoning-trace generation conditioned on a fixed classification decision.

For a given input $x_i$ and prompting strategy $p\in\mathcal{P}$, we first produce a decision
\begin{equation}
\hat{y}_{i}^{(p)} = f_{\mathrm{clf}}(x_i; p),
\label{eq:clf_prompt_only}
\end{equation}
where $f_{\mathrm{clf}}$ is an LLM-based classifier invoked under fixed decoding and formatting constraints.
Classification is separated from reasoning-trace generation so that variability in the generated traces can be analyzed independently of variability in the decision itself.

Conditioned on $(x_i,\hat{y}_{i}^{(p)})$, we then generate $K$ independent free-form reasoning traces using stochastic decoding.
Each trace is segmented into an ordered sequence of textual units, which are subsequently mapped to discrete semantic states as described in Section~\ref{subsec:method_state_repr}.
We refer to the resulting ordered sequence of semantic states as a reasoning trajectory:
\begin{equation}
r^{(k)}_{i,p}
=
\big(
s^{(k)}_{i,p,1},
\ldots,
s^{(k)}_{i,p,T^{(k)}_{i,p}}
\big),
\qquad
k=1,\ldots,K,
\label{eq:traj_def}
\end{equation}
where each $s^{(k)}_{i,p,t}$ is a discrete semantic state corresponding to one segmented textual unit and $T^{(k)}_{i,p}$ is the trajectory length.

Because these trajectories are generated after and conditioned on a fixed prediction, they are interpreted as observable post-decision reasoning traces rather than direct measurements of the model's latent causal reasoning process.
\noindent In operational terms, the classifier first produces a fixed label;
that label is included as conditioning information during repeated rationale
generation. The sampled rationales are then segmented, embedded, clustered,
and summarized through empirical category-transition counts. Fixing the label
separates variation in the generated rationales from variation in the
classification decision, but does not establish that the rationales caused
the decision.
 The proposed framework therefore characterizes the structure and variability of generated reasoning trajectories without assuming that they faithfully recover the internal mechanism that produced the classification decision.

\subsection{State Representation and Discretization}
\label{subsec:method_state_repr}

Each reasoning trace segment is mapped to an embedding
$\phi(\cdot)\in\mathbb{R}^d$.
These continuous representations are subsequently discretized to construct a finite semantic state space suitable for Markov modeling.

In our implementation, the embedding function $\phi(\cdot)$ is instantiated using a pretrained sentence-level embedding model.
Unless otherwise stated, we use OpenAI's \texttt{text-embedding-3-large}, which produces dense, 3{,}072-dimensional representations designed to capture semantic similarity at the level of short explanatory statements.
Embeddings are computed independently for each reasoning trace segment and cached to ensure reproducibility and to avoid repeated API calls across runs.

We denote the resulting discrete state space by $\mathcal{S}$.

The induced semantic states should be interpreted as analytical abstractions over semantically similar reasoning trace segments rather than latent internal states of the language model.

To obtain a finite and interpretable analytical state space, we discretize the continuous embedding space using K-means clustering, inducing a set of semantic states
$\mathcal{S}=\{s_1,\ldots,s_{|\mathcal{S}|}\}$.
Each reasoning trace segment is mapped to the corresponding cluster index, which serves as its discrete Markov state.

\noindent In our experiments, clustering produced $|\mathcal{S}| = 60$ semantic states. This granularity was selected to preserve semantic interpretability while avoiding excessive fragmentation of the state space across prompts and inputs, providing a practical balance between expressiveness and statistical robustness for the observed reasoning trajectories.

For interpretability only, each induced state is optionally assigned a human-readable semantic label using a large language model (LLM), conditioned on representative reasoning trace segments from the cluster.
This labeling step does \emph{not} affect the construction of the Markov chains or any metric computation; it is used solely for analysis, visualization, and qualitative discussion.
\noindent The choice of 60 clusters is an operational granularity, not a
demonstrated optimum or evidence of stability to other cluster counts. Human
expert agreement with cluster assignments was not measured; interpreted
labels should therefore not be treated as validated clinical concepts.

The final decision is treated as an absorbing state $\hat{y}$, enforced by
\begin{equation}
P(\hat{y}\mid \hat{y})=1.
\end{equation}

\noindent The absorbing state is part of the proposed analytical abstraction. Although the theoretical formulation assumes an absorbing decision state, empirical trajectories may terminate before reaching it because of maximum-length constraints or malformed outputs. Accordingly, the reported absorption probabilities are estimated empirically as the proportion of trajectories that successfully reach the decision state.

\subsection{Per-Instance Markov Chain Estimation}
\label{subsec:method_markov_instance}

For each input $x_i$ and strategy $p$, we define the empirical transition counts from the $K$ sampled trajectories:
\begin{equation}
C_{i,p}(a\rightarrow b)=\sum_{k=1}^{K}\sum_{t=1}^{T^{(k)}_{i,p}-1}\mathbb{I}\!\left[s^{(k)}_{i,p,t}=a,\ s^{(k)}_{i,p,t+1}=b\right],
\label{eq:counts_instance}
\end{equation}
and, for states with at least one observed outgoing transition, the corresponding per-instance transition matrix
\begin{equation}
P_{i,p}(b\mid a)=\frac{C_{i,p}(a\rightarrow b)}{\sum_{b'\in\mathcal{S}} C_{i,p}(a\rightarrow b')}.
\label{eq:P_instance}
\end{equation}
This yields an instance-specific empirical Markov chain $\mathcal{M}_{i,p}=(\mathcal{S},P_{i,p})$ summarizing the reasoning-trajectory dynamics induced by $p$ on $x_i$. It is used as a finite-sample structural representation rather than as a dense estimate of an underlying latent process.
\noindent Re-entering the same category records a semantic recurrence in
this coarse coding. It does not imply a return to an identical token history
or internal model state. The transition frequencies are descriptive; the
first-order dependence assumption is not independently tested here.

\subsection{Markovian Metrics}
\label{subsec:method_metrics}

We summarize the observed traces using complementary structural descriptors. Instance-level quantities are aggregated using Eq.~\eqref{eq:agg_mean}; inter-strategy divergence is evaluated at the strategy level. These descriptors should not be read as independent measures of model confidence.

\noindent\textbf{(1) Transition Entropy.}
For each state $a$, define local transition entropy
\begin{equation}
H_{i,p}(a)=-\sum_{b\in\mathcal{S}} P_{i,p}(b\mid a)\log P_{i,p}(b\mid a),
\end{equation}
and an instance-level entropy aggregated via the empirical visitation distribution $\hat{\pi}_{i,p}(a)$ estimated from the sampled reasoning trajectories:
\begin{equation}
H_{i,p}=\sum_{a\in\mathcal{S}} \hat{\pi}_{i,p}(a)\,H_{i,p}(a).
\label{eq:entropy_instance}
\end{equation}

\noindent\textbf{(2) Absorption Time.}
We report the mean observed number of transitions as a trajectory-length proxy for terminal behavior (rather than a fundamental-matrix estimate of expected hitting time):
\begin{equation}
T^{\mathrm{abs}}_{i,p}=\frac{1}{K}\sum_{k=1}^{K}\left(T^{(k)}_{i,p}-1\right).
\label{eq:abs_time}
\end{equation}
For truncated or malformed traces, this observed-length statistic must not be interpreted as an unconditional expected hitting time.

\noindent\textbf{(3) State Revisit Rate.}
For each trajectory, define revisit rate as the fraction of steps revisiting previously seen states; then average across runs:
\begin{equation}
R_{i,p}=\frac{1}{K}\sum_{k=1}^{K}\left(1-\frac{\left|\{s^{(k)}_{i,p,t}\}_{t=1}^{T^{(k)}_{i,p}}\right|}{T^{(k)}_{i,p}}\right).
\label{eq:revisit}
\end{equation}

\noindent\textbf{(4) Finite-Sample Structural Variability Across Stochastic Runs.}
To quantify within-input structural variability under stochastic
reasoning-trace generation, we split the $K$ trajectories into two
disjoint groups $\mathcal{K}_1,\mathcal{K}_2$ (e.g., first half vs. second
half), estimate two transition matrices $P_{i,p}^{(1)}$ and
$P_{i,p}^{(2)}$ using Eq.~(4)--(5), and define
\begin{equation}
\Delta_{i,p}
=
\left\|
P_{i,p}^{(1)} - P_{i,p}^{(2)}
\right\|_F .
\label{eq:stability}
\end{equation}
Here, $\|\cdot\|_F$ denotes the Frobenius norm. Larger values indicate
greater finite-sample differences between the observed transition
structures. Because only $K=3$ stochastic trajectories are available
per input--strategy pair, $\Delta_{i,p}$ should be interpreted as a
coarse finite-sample indicator of structural variability rather than
as a precise instance-level estimate of reasoning stability. We
therefore use it primarily to characterize aggregate differences
across prompting strategies and evaluation regimes.

\noindent\textbf{(5) Inter-Strategy Distributional Separation.}
For any two probability distributions $u$ and $v$ on a common
support, Jensen--Shannon divergence is defined as
\begin{equation}
\mathrm{JS}(u,v)=\tfrac12\mathrm{KL}(u\|m)+\tfrac12\mathrm{KL}(v\|m),
\quad m=\tfrac12(u+v).
\label{eq:js_general}
\end{equation}
The corresponding Jensen--Shannon distance is
$\sqrt{\mathrm{JS}(u,v)}$. Importantly, a Markov chain with an
absorbing terminal state need not yield an informative nondegenerate
stationary distribution. The pairwise figures retained from the
original report (Table~\ref{tab:jsd_ablations}) cannot be
independently tied to a particular probability-distribution
construction using the verified evidence available for this version.
We consequently treat them as originally reported descriptive
comparisons, not as validated stationary-state divergences or
independent evidence of long-run dynamics. The two measures and their
underlying distributions must not be conflated.

\subsection{Dataset-Level Aggregation of Markovian Metrics}
\label{subsec:method_aggregation}

Our goal is to report, for each strategy $p$, Markovian metrics aggregated over all inputs in a dataset split (IS or OOS).
Let $m(\mathcal{M}_{i,p})$ be any scalar metric computed from the per-instance chain (or directly from the sampled reasoning trajectories).
We define the dataset-level aggregation for a split $\mathcal{D}_\star\subseteq\mathcal{D}$ with $|\mathcal{D}_\star|=N_\star$ as
\begin{equation}
\overline{m}_{p}(\mathcal{D}_\star)=\frac{1}{N_\star}\sum_{(x_i,y_i)\in\mathcal{D}_\star} m(\mathcal{M}_{i,p}),
\label{eq:agg_mean}
\end{equation}
and report dispersion using either standard deviation or a non-parametric bootstrap confidence interval over instances.

This instance$\rightarrow$metric$\rightarrow$aggregate protocol is our primary evaluation because it measures \emph{typical per-input} reasoning-trajectory dynamics and remains robust to heterogeneity across inputs.
(As a secondary analysis, one may also construct a global empirical chain per strategy by pooling transition counts across $i$; we treat that as an optional ablation.)

\subsection{In-Sample vs.\ Out-of-Sample Dynamics}
\label{subsec:method_is_oos}

We evaluate all aggregated metrics separately on in-sample and out-of-sample splits, $\mathcal{D}_{\mathrm{IS}}$ and $\mathcal{D}_{\mathrm{OOS}}$:
\begin{equation}
\overline{m}_{p}(\mathcal{D}_{\mathrm{IS}}),\qquad \overline{m}_{p}(\mathcal{D}_{\mathrm{OOS}}),
\end{equation}
and report the generalization gap
\begin{equation}
\Delta^{\mathrm{gen}}_{p}(m)=\overline{m}_{p}(\mathcal{D}_{\mathrm{OOS}})-\overline{m}_{p}(\mathcal{D}_{\mathrm{IS}}).
\label{eq:gen_gap}
\end{equation}

This tests whether the relative aggregate structural patterns associated
with each prompting strategy remain qualitatively consistent across
in-sample and out-of-sample evaluation regimes.

\section{Experimental Setup}
\label{sec:experimental_setup}

This section summarizes the concrete experimental instantiation of the framework introduced in Section~\ref{sec:method}. Unless otherwise stated, all procedures are executed independently on the in-sample (IS) and out-of-sample (OOS) splits to prevent information leakage and enable controlled robustness analysis. Figure~\ref{fig:workflow_overview} provides an overview of the complete workflow.

\begin{figure}[tb]
\centering
\fbox{%
\begin{minipage}{0.92\columnwidth}
\scriptsize\ttfamily
\setlength{\tabcolsep}{0pt}
\renewcommand{\arraystretch}{0.95}
\begin{tabular}{p{0.94\columnwidth}}
\textbf{Experimental Workflow Overview} \\ \hline
Dataset \\[0.15em]
$\downarrow$ Split: IS / OOS \\[0.15em]
$\downarrow$ Classification (per prompt strategy) \\[-0.1em]
\hspace*{1.25em}{\scriptsize (deterministic decoding, $T=0$)} \\[0.15em]
$\downarrow$ Reasoning-trace generation (stochastic) \\[-0.1em]
\hspace*{1.25em}{\scriptsize ($K$ traces per (instance, prompt))} \\[0.15em]
$\downarrow$ Trace segmentation (sentence-level) \\[0.15em]
$\downarrow$ Semantic state construction \\[-0.1em]
\hspace*{1.25em}{\scriptsize (embeddings + clustering + optional labeling)} \\[0.15em]
$\downarrow$ Markov chain estimation and metrics \\[-0.1em]
\hspace*{1.25em}{\scriptsize (entropy, structural variability, absorption, JS distance)} \\[0.15em]
$\downarrow$ Aggregation: per strategy and split (IS vs OOS) \\
\end{tabular}
\end{minipage}
}
\caption{Overview of the experimental workflow, from dataset splitting to stochastic reasoning-trace generation, trace segmentation, semantic state construction, Markov chain estimation, and aggregation across prompting strategies and dataset splits.}
\label{fig:workflow_overview}
\end{figure}

\subsection{Step-by-Step Experimental Pipeline}
\label{subsec:step_by_step}

\textbf{Step 1 (Dataset preparation).}
The dataset $\mathcal{D}=\{(x_i,y_i)\}_{i=1}^{N}$ is partitioned into disjoint IS and OOS subsets, and all subsequent processing is performed independently on each split.

\textbf{Step 2 (Deterministic classification).}
For every input $x_i$ and prompting strategy $p\in\mathcal{P}$, a deterministic prediction $\hat{y}_i^{(p)}$ is obtained according to Eq.~\eqref{eq:clf_prompt_only}. This fixed prediction serves as the anchor for all subsequent reasoning-trace analysis.

\textbf{Step 3 (Stochastic reasoning-trace generation).}
Conditioned on $(x_i,\hat{y}_i^{(p)})$, we generate $K=3$ independent reasoning traces following Eq.~\eqref{eq:traj_def}. Stochasticity is introduced exclusively at this stage.

\textbf{Step 4 (Trace segmentation and semantic abstraction).}
Reasoning traces are segmented into sentence-level units, embedded, and clustered independently on each split to construct the finite semantic state spaces $\mathcal{S}_{\mathrm{IS}}$ and $\mathcal{S}_{\mathrm{OOS}}$ as described in Section~\ref{subsec:method_state_repr}. Optional state labels are used only for interpretation.

\textbf{Step 5 (Per-instance Markov modeling).}
For each $(i,p)$, transition counts are converted into an empirical Markov chain according to Eqs.~\eqref{eq:counts_instance}--\eqref{eq:P_instance}, with the final decision represented as an absorbing state.

\textbf{Step 6 (Metric computation and aggregation).}
The five Markovian metrics introduced in Section~\ref{subsec:method_metrics} are computed for every instance, aggregated using Eq.~\eqref{eq:agg_mean}, and compared across prompting strategies and IS/OOS splits through the generalization gap in Eq.~\eqref{eq:gen_gap}.

\section{Results}
\label{sec:results}

This section reports empirical results on classification outcomes, stochastic reasoning-trace generation, and the Markovian properties of the resulting reasoning trajectories induced by different prompting strategies.
All results are reported on the out-of-sample (OOS) split unless otherwise stated, using identical experimental configurations across strategies.

\subsection{Classification Performance across Prompting Strategies}

\label{subsec:classification_results}

Classification decisions are obtained deterministically
for each input--strategy pair and serve as fixed anchors
for subsequent stochastic reasoning-trace generation,
as described in Section~III.

The primary objective of this study is to characterize
prompt-induced differences in observable reasoning
structure rather than to benchmark predictive
classification performance. Accordingly, the analyses
reported below focus on transition entropy, trajectory
length, empirical absorption behavior, and other
structural descriptors. These measurements complement
conventional classification metrics but should not be
interpreted as demonstrating equivalent predictive
performance across prompting strategies.

\subsection{Stochastic Reasoning Generation and Semantic Abstraction}
\label{subsec:reasoning_generation}

We next examine the generation of stochastic reasoning traces and their subsequent abstraction into semantic reasoning trajectories.
Each deterministic classification decision is followed by $K=3$ independently sampled reasoning traces, which are segmented into sentence-level reasoning trace segments and discretized into semantic states.

Table~\ref{tab:a2_examples} presents representative examples of reasoning trace segments and their associated semantic state assignments.
These examples illustrate how free-form reasoning traces are abstracted into a finite and interpretable semantic state space, enabling quantitative analysis of reasoning-trajectory dynamics while preserving semantic structure.

\begin{table}[tb]
\caption{Examples of reasoning trace segments and their corresponding semantic state assignments during semantic state construction.}
\label{tab:a2_examples}
\centering
\scriptsize
\setlength{\tabcolsep}{4pt}
\begin{tabularx}{\columnwidth}{>{\raggedright\arraybackslash}X >{\raggedright\arraybackslash}X}
\hline
\textbf{Reasoning Trace Segment (Excerpt)} & \textbf{Semantic State} \\
\hline
Persistent low mood and lack of motivation &
Depressive symptom recognition \\

No mention of suicidal ideation or self-harm &
Risk factor exclusion \\

Evidence suggests moderate depressive indicators &
Diagnostic aggregation \\
\hline
\end{tabularx}
\end{table}

\subsection{Prompt-Induced Structural Uncertainty Profiles}
\noindent\textbf{Reading the comparisons.} Differences in generated
trace length are expected to depend partly on prompt format; the longer
Chain-of-Thought traces are not by themselves a new finding. Entropy and
empirical termination summarize distinct observables, but the present
analyses do not fully isolate either descriptor from length effects. We
therefore treat the three measures as complementary descriptions, not as
evidence that a particular strategy reasons better or more faithfully.

\label{subsec:markov_metrics}

Reasoning trajectories are modeled as discrete-time Markov chains over semantic states.
From these chains, we compute transition entropy, average trajectory length,
absorption behavior, and finite-sample structural variability metrics,
aggregated at the prompt level.

Table~\ref{tab:a3_prompt_metrics} reports aggregated Markovian metrics for
each prompting strategy on the OOS split. Chain-of-Thought prompting produces
longer reasoning trajectories with higher transition entropy, indicating
greater diversity in the observed transition dynamics. In contrast, Direct
Instruction yields shorter trajectories with more concentrated transition
dynamics, while Structured Reasoning occupies an intermediate structural
regime. These differences characterize distinct prompt-induced structural
uncertainty profiles rather than an ordering of reasoning quality; in
particular, higher transition entropy reflects greater observed transition
diversity and should not be interpreted as lower model confidence or greater
epistemic uncertainty.

\begin{table}[tb]
\caption{Aggregated Markovian metrics for each prompting strategy on the OOS split. Absorption probability is empirical and may be $<1$ due to trajectory truncation.}
\label{tab:a3_prompt_metrics}
\centering
\scriptsize
\setlength{\tabcolsep}{4pt}
\begin{tabularx}{\columnwidth}{>{\raggedright\arraybackslash}X c c c}
\hline
\textbf{Prompt Strategy} & \textbf{Entropy} & \textbf{Avg. Steps} & \textbf{Absorption Prob.} \\
\hline
Direct Instruction (DI) & 0.41 & 8.9 & 0.97 \\
Structured Reasoning (SR) & 0.48 & 9.4 & 0.94 \\
Chain-of-Thought (CoT) & 0.56 & 10.7 & 0.91 \\
\hline
\end{tabularx}
\end{table}

\begin{figure*}[!t]
\centering
\includegraphics[width=0.86\textwidth]{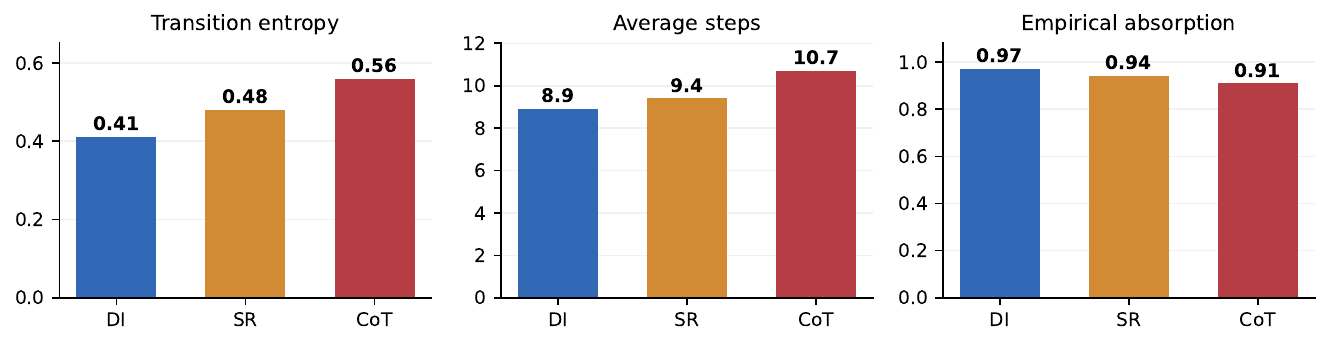}
\caption{Observed trace descriptors on the OOS split. Each panel uses its own axis scale and starts at zero; bar heights should not be compared between panels. Values are descriptive, not measures of reasoning correctness or model confidence.}
\label{fig:metrics_comparison}
\end{figure*}

\subsection{Inter-Strategy Divergence}
\label{subsec:inter_strategy_divergence}

Table~\ref{tab:jsd_ablations}(a) preserves the pairwise
Jensen--Shannon figures reported in the original study: DI--SR
(0.12), DI--CoT (0.21), and SR--CoT (0.18). The largest originally
reported separation is between DI and CoT. These figures are
presented for descriptive completeness only: the original
probability-distribution construction and divergence-versus-distance
convention have not been independently established from the
available material. They therefore do not substantiate claims about
stationary occupancies, long-run dynamics, or reasoning quality.

\subsection{Ablation Studies}
\label{subsec:ablation_results}

Finally, we assess the robustness of the observed reasoning-trajectory dynamics under controlled ablations.
Table~\ref{tab:jsd_ablations}(b) summarizes the impact of removing meta-level reasoning trace segments and collapsing consecutive duplicate semantic states.

Across ablations, the number of induced semantic states and transition entropy
change only marginally. These results provide robustness evidence that the
observed aggregate structural patterns are not primarily driven by boilerplate
language or local repetition. They should not, however, be interpreted as
evidence of invariance or stability of the underlying semantic state space.

\begin{table*}[t]
\caption{Complementary OOS results: (a) originally reported pairwise Jensen--Shannon figures between prompting strategies; and (b) robustness under controlled ablations.}
\label{tab:jsd_ablations}
\centering
\small
\setlength{\tabcolsep}{5pt}
\renewcommand{\arraystretch}{1.12}
\begin{minipage}[t]{0.49\textwidth}
\centering
\textbf{(a) Inter-strategy divergence}\\[0.5em]
\begin{tabular*}{0.90\linewidth}{@{\extracolsep{\fill}}lccc@{}}
\toprule
 & DI & SR & CoT \\
\midrule
DI & -- & 0.12 & 0.21 \\
SR & 0.12 & -- & 0.18 \\
CoT & 0.21 & 0.18 & -- \\
\bottomrule
\end{tabular*}
\end{minipage}%
\hfill
\begin{minipage}[t]{0.49\textwidth}
\centering
\textbf{(b) Ablation results}\\[0.5em]
\begin{tabular*}{0.90\linewidth}{@{\extracolsep{\fill}}lcc@{}}
\toprule
Setting & States & Entropy (DI) \\
\midrule
Full model & 60 & 0.41 \\
Drop-meta & 59 & 0.42 \\
Collapse duplicates & 60 & 0.40 \\
\bottomrule
\end{tabular*}
\end{minipage}
\end{table*}

\begin{figure}[tb]
\centering
\includegraphics[width=\columnwidth]{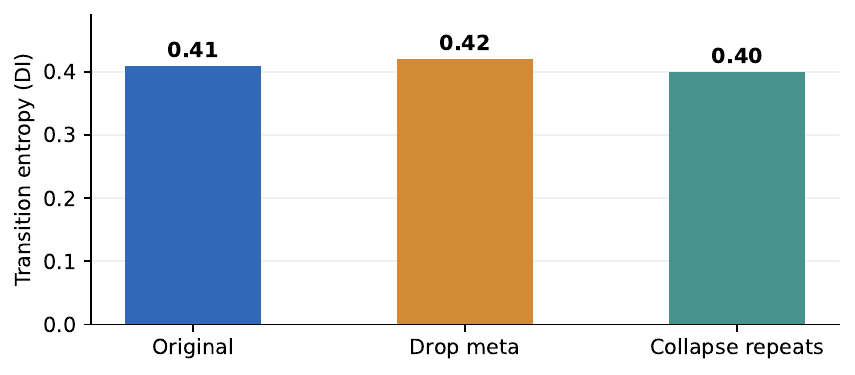}
\caption{Reported OOS Direct Instruction transition entropy for the original representation and two existing ablations (Table~\ref{tab:jsd_ablations}(b)). Small changes describe these specific manipulations and are not a general sensitivity analysis.}
\label{fig:di_ablation_entropy}
\end{figure}

\section{Discussion}
\label{sec:discussion}
\noindent\textbf{Primary contribution: structural observability.}
The central contribution is not the observation that CoT produces
longer or more diverse text. It is a quantitative framework for making
prompt-induced differences in observable rationale structure
measurable and comparable alongside conventional accuracy and F1.
By mapping sampled textual traces to semantic categories and analyzing
their transitions, the method exposes a complementary behavioral
dimension that output-level classification metrics do not directly
capture. This is a descriptive auditing instrument, not a test of
reasoning faithfulness or a certificate of trustworthy decisions.

\noindent\textbf{Implications for trustworthy evaluation.} The value of
the proposed analysis is observability: an auditor can compare how prompt
choices alter the organization of generated rationale text without
relying exclusively on classification metrics. Such diagnostics can complement
output-level testing and help identify dependencies on prompt design. They
do not by themselves certify safety, clinical reliability, faithful
explanations, or alignment. Clinical interview transcripts provide a
consequential test case with semantically rich inputs, not evidence of
clinical deployment readiness or domain-general validity.

Our results show that prompting strategies induce distinct and measurable
structural uncertainty profiles in generated reasoning trajectories. Direct
Instruction (DI) produces shorter trajectories with lower transition entropy
and higher empirical absorption probability, corresponding to more
concentrated observed transition dynamics. Chain-of-Thought (CoT) produces
longer trajectories with higher transition entropy, corresponding to greater
diversity in the observed transition dynamics, while Structured Reasoning
(SR) occupies an intermediate structural regime. These relative patterns
remain qualitatively consistent across in-sample and out-of-sample evaluation,
and the reported ablations provide limited evidence that these aggregate
patterns persist under the two tested text-manipulation conditions.

\noindent\textbf{Distinguishing Trace Length from Structural Diversity.}
Although longer rationales may be expected under Chain-of-Thought
prompting, greater structural diversity does not follow automatically
from increased length. Longer traces can exhibit highly repetitive
or nearly deterministic transition patterns, whereas shorter traces
can involve less predictable transitions between semantic categories.
Transition entropy therefore captures a different descriptive property
from trajectory length. This distinction motivates measuring both
quantities rather than inferring structural diversity from prompt
format alone. Our findings provide an empirical characterization
of these differences, although the present experiments do not isolate
the contribution of trace length from other prompt-induced effects.

These findings characterize DI, SR, and CoT as distinct prompt-induced
structural uncertainty regimes rather than as an ordering of reasoning
quality. In particular, lower transition entropy indicates more concentrated
observed transition dynamics, whereas higher entropy indicates greater
transition diversity. Neither should be interpreted by itself as evidence of
better reasoning, greater model confidence, or greater epistemic uncertainty.
Similarly, the finite-sample structural variability measure provides a coarse
indicator of differences between transition structures observed across
stochastic samples; with only $K=3$ trajectories per input--strategy pair, it
does not support precise instance-level claims about reasoning stability.

The distinction from classification performance further illustrates the value
of structure-level analysis. Prompting strategies can induce different trajectory lengths, transition
diversity, absorption behavior, and structural variability; these
descriptors provide information distinct from predictive performance. Output-level and
trajectory-level analyses therefore characterize different aspects of
prompting behavior. The Markovian framework is intended to complement, rather
than replace, conventional predictive evaluation by making these structural
differences quantitatively observable.

More broadly, the results identify prompting strategy itself as a source of
measurable structural variation under stochastic reasoning generation.
Because semantic state construction is performed independently within the
in-sample and out-of-sample splits, the observed cross-regime consistency
concerns relative aggregate structural patterns rather than invariance of a
shared semantic state space. The framework therefore supports comparisons of
how prompting strategies organize generated reasoning trajectories without
requiring claims about latent reasoning mechanisms or treating the resulting
metrics as measures of model uncertainty in a broader probabilistic sense.

\section{Conclusions and Future Work}
\label{sec:conclusion_future}

This work introduced a Markovian framework for quantifying prompt-induced
structural uncertainty in LLM reasoning trajectories represented over discrete
semantic states. By analyzing transition diversity, trajectory length,
absorption behavior, finite-sample structural variability, and inter-strategy
divergence, the framework complements conventional output-based evaluation
with a structural characterization of how prompting strategies shape generated
reasoning trajectories under stochastic sampling. For sensitive applications such as depression-related clinical interview analysis, the framework provides an additional layer of structural observability that can support the evaluation and auditing of prompt-conditioned LLM behavior, while remaining distinct from clinical validation or safety assurance.

Across in-sample and out-of-sample evaluation, DI, SR, and CoT exhibit distinct
structural uncertainty profiles in the observed rationale traces. DI produces more concentrated transition dynamics and
shorter trajectories, CoT exhibits greater transition diversity and longer
trajectories, and SR occupies an intermediate structural regime. These relative
patterns remain qualitatively consistent across evaluation regimes, while
controlled ablations provide additional robustness evidence for the observed
aggregate structural patterns. Because semantic states are constructed
independently within each split, these results should not be interpreted as
evidence of invariance or stability of a shared semantic state space.

Future work will explore alternative state representations and discretization
schemes, increase the number of stochastic trajectories used to characterize
finite-sample structural variability, and extend the analysis across multiple
model families, scales, datasets, and prompting strategies. More broadly, this
framework provides a basis for studying prompting strategy as a source of
measurable structural variation in generated reasoning, while keeping such
trajectory-level uncertainty distinct from model confidence or broader notions
of probabilistic uncertainty.

\section{Limitations}
\label{sec:limitations}
\noindent\textbf{Unvalidated abstraction and coverage.} No independent
human validation of the embedding-based clusters is reported, and the
60-state resolution was not subjected to a reported hyperparameter
sensitivity study. The analysis covers one dataset and does not establish
generalization to other domains or model families. Because a first-order
empirical transition summary need not recover higher-order dependencies,
reported semantic revisits cannot be interpreted as revisits to identical
internal LLM states. Prompt-induced differences may partly reflect response
length and instruction format; the available ablations are not exhaustive
controls for these alternatives.

Our analysis discretizes reasoning steps into semantic states via embedding-based
clustering ($K$-means, $|\mathcal{S}|=60$). While this enables tractable modeling,
results may vary with different clustering choices or granularities. The Markov
assumption (transitions depend only on the current state) is adopted for
tractability and does not claim to reflect latent reasoning mechanisms.

Further, due to computational constraints, we sample $K=3$ trajectories per
instance, supporting aggregate comparisons but limiting the precision of
instance-level structural variability estimates. Future work should explore
denser sampling ($K \geq 10$). Finally, we analyze structural properties of
generated reasoning trajectories, not semantic correctness. The framework
compares prompting strategies rather than validating individual explanations.

\bibliographystyle{IEEEtran}
\bibliography{custom}

@inproceedings{brown2020language,
  author = {Brown, Tom B. and Mann, Benjamin and Ryder, Nick and Subbiah, Melanie and Kaplan, Jared and Dhariwal, Prafulla and Neelakantan, Arvind and Shyam, Pranav and Sastry, Girish and Askell, Amanda and others},
  title = {Language Models are Few-Shot Learners},
  booktitle = {Advances in Neural Information Processing Systems},
  volume = {33},
  pages = {1877--1901},
  year = {2020},
  url = {https://arxiv.org/abs/2005.14165}
}

@inproceedings{vaswani2017attention,
  author = {Vaswani, Ashish and Shazeer, Noam and Parmar, Niki and Uszkoreit, Jakob and Jones, Llion and Gomez, Aidan N. and Kaiser, {\L}ukasz and Polosukhin, Illia},
  title = {Attention Is All You Need},
  booktitle = {Advances in Neural Information Processing Systems},
  volume = {30},
  year = {2017},
  url = {https://arxiv.org/abs/1706.03762}
}

@inproceedings{wei2022cot,
  author = {Wei, Jason and Wang, Xuezhi and Schuurmans, Dale and Bosma, Maarten and Xia, Fei and Chi, Ed and Le, Quoc V. and Zhou, Denny},
  title = {Chain-of-Thought Prompting Elicits Reasoning in Large Language Models},
  booktitle = {Advances in Neural Information Processing Systems},
  volume = {35},
  year = {2022},
  url = {https://arxiv.org/abs/2201.11903}
}

@inproceedings{kojima2022zeroshot,
  author = {Kojima, Takeshi and Gu, Shixiang Shane and Reid, Machel and Matsuo, Yutaka and Iwasawa, Yusuke},
  title = {Large Language Models are Zero-Shot Reasoners},
  booktitle = {Advances in Neural Information Processing Systems},
  volume = {35},
  year = {2022},
  url = {https://arxiv.org/abs/2205.11916}
}

@inproceedings{wang2022selfconsistency,
  author = {Wang, Xuezhi and Wei, Jason and Schuurmans, Dale and Le, Quoc V. and Chi, Ed H. and Narang, Sharan and Chowdhery, Aakanksha and Zhou, Denny},
  title = {Self-Consistency Improves Chain of Thought Reasoning in Language Models},
  booktitle = {International Conference on Learning Representations},
  year = {2023},
  url = {https://arxiv.org/abs/2203.11171}
}

@inproceedings{zhao2021calibrate,
  author = {Zhao, Zihao and Wallace, Eric and Feng, Shi and Klein, Dan and Singh, Sameer},
  title = {Calibrate Before Use: Improving Few-Shot Performance of Language Models},
  booktitle = {Proceedings of the 38th International Conference on Machine Learning},
  series = {Proceedings of Machine Learning Research},
  volume = {139},
  pages = {12697--12706},
  year = {2021},
  url = {https://proceedings.mlr.press/v139/zhao21c.html}
}

@misc{perez2021truefewshot,
  author = {Perez, Ethan and Kiela, Douwe and Cho, Kyunghyun},
  title = {True Few-Shot Learning with Language Models},
  year = {2021},
  eprint = {2105.11447},
  archivePrefix = {arXiv},
  url = {https://arxiv.org/abs/2105.11447}
}

@article{liu2021pretrainpromptpredict,
  author = {Liu, Pengfei and Yuan, Weizhe and Fu, Jinlan and Jiang, Zhengbao and Hayashi, Hiroaki and Neubig, Graham},
  title = {Pre-train, Prompt, and Predict: A Systematic Survey of Prompting Methods in Natural Language Processing},
  journal = {ACM Computing Surveys},
  volume = {55},
  number = {9},
  articleno = {195},
  year = {2023},
  doi = {10.1145/3560815}
}

@misc{white2024promptpatterns,
  author = {White, Jules and Fu, Quchen and Hays, Sam and Sandborn, Michael and Olea, Carlos and Gilbert, Henry and Elnashar, Ashraf and Spencer-Smith, Jesse and Schmidt, Douglas C.},
  title = {A Prompt Pattern Catalog to Enhance Prompt Engineering with {ChatGPT}},
  year = {2023},
  eprint = {2302.11382},
  archivePrefix = {arXiv},
  url = {https://arxiv.org/abs/2302.11382}
}

@article{zhu2023promptbench,
  author = {Zhu, Kaijie and Zhao, Qinlin and Chen, Hao and Wang, Jindong and Xie, Xing},
  title = {{PromptBench}: A Unified Library for Evaluation of Large Language Models},
  journal = {Journal of Machine Learning Research},
  volume = {25},
  number = {254},
  pages = {1--22},
  year = {2024},
  url = {https://jmlr.org/papers/v25/24-0023.html}
}

@inproceedings{turpin2023unfaithful,
  author = {Turpin, Miles and Michael, Julian and Perez, Ethan and Bowman, Samuel R.},
  title = {Language Models Don't Always Say What They Think: Unfaithful Explanations in Chain-of-Thought Prompting},
  booktitle = {Advances in Neural Information Processing Systems},
  volume = {36},
  year = {2023},
  url = {https://proceedings.neurips.cc/paper_files/paper/2023/hash/ed3fea9033a80fea1376299fa7863f4a-Abstract-Conference.html}
}

@inproceedings{jain2019attention,
  author = {Jain, Sarthak and Wallace, Byron C.},
  title = {Attention is not Explanation},
  booktitle = {Proceedings of the 2019 Conference of the North American Chapter of the Association for Computational Linguistics: Human Language Technologies},
  pages = {3543--3556},
  year = {2019},
  doi = {10.18653/v1/N19-1357},
  url = {https://aclanthology.org/N19-1357/}
}

@misc{zekri2024llmsmarkov,
  author = {Zekri, Oussama and Odonnat, Ambroise and Benechehab, Abdelhakim and Bleistein, Linus and Boull{\'e}, Nicolas and Redko, Ievgen},
  title = {Large Language Models as Markov Chains},
  year = {2024},
  eprint = {2410.02724},
  archivePrefix = {arXiv},
  url = {https://arxiv.org/abs/2410.02724}
}

@inproceedings{gratch2014daic,
  author = {Gratch, Jonathan and Artstein, Ron and Lucas, Gale and Stratou, Giota and Scherer, Stefan and Nazarian, Angela and Wood, Rachel and Boberg, Jill and DeVault, David and Marsella, Stacy and Traum, David and Rizzo, Skip and Morency, Louis-Philippe},
  title = {The Distress Analysis Interview Corpus of Human and Computer Interviews},
  booktitle = {Proceedings of the Ninth International Conference on Language Resources and Evaluation},
  pages = {3123--3128},
  address = {Reykjavik, Iceland},
  publisher = {European Language Resources Association},
  year = {2014},
  url = {https://aclanthology.org/L14-1421/}
}

@inproceedings{valstar2016avec,
  author = {Valstar, Michel and Schuller, Bj{\"o}rn and Smith, Kevin and Eyben, Florian and Jiang, Bin and Bilakhia, Saurabh and Schnieder, Sebastian and Cowie, Roddy and Pantic, Maja},
  title = {{AVEC} 2016: Depression, Mood, and Emotion Recognition Workshop and Challenge},
  booktitle = {Proceedings of the 6th International Workshop on Audio/Visual Emotion Challenge},
  year = {2016},
  doi = {10.1145/2988257.2988263}
}

@inproceedings{ringeval2017avec,
  author = {Ringeval, Fabien and Schuller, Bj{\"o}rn and Valstar, Michel and Cowie, Roddy and Kaya, Heysem and Schmitt, Maximilian and Amiriparian, Shahin and Cummins, Nicholas and Scherer, Stefan and Gratch, Jonathan and others},
  title = {{AVEC} 2017: Real-Life Depression, and Affect Challenge and Workshop},
  booktitle = {Proceedings of the 7th Annual Workshop on Audio/Visual Emotion Challenge},
  year = {2017},
  doi = {10.1145/3133944.3133953}
}

@inproceedings{alhanai2018detecting,
  author = {Al Hanai, Tuka and Ghassemi, Mohammad and Glass, James},
  title = {Detecting Depression with Audio/Text Sequence Modeling of Interviews},
  booktitle = {Proceedings of Interspeech},
  year = {2018},
  url = {https://arxiv.org/abs/1804.07079}
}

\end{document}